\documentclass[]{style}

\usepackage{graphicx}
\usepackage{float}
\usepackage{adjustbox}

\usepackage{array}
\usepackage{booktabs}
\usepackage{tabularx}
\usepackage{multirow}
\usepackage{makecell}
\usepackage{colortbl}

\usepackage{amsmath}
\usepackage{amssymb}
\usepackage{mathtools}
\usepackage{amsthm}
\usepackage{bm}

\usepackage{fontawesome5}
\usepackage{inconsolata}

\usepackage{ragged2e}
\usepackage{needspace}

\ifdefined\DeclareUnicodeCharacter
\DeclareUnicodeCharacter{00D7}{\ensuremath{\times}}
\DeclareUnicodeCharacter{2011}{-}
\DeclareUnicodeCharacter{2013}{--}
\DeclareUnicodeCharacter{2014}{---}
\DeclareUnicodeCharacter{2019}{'}
\DeclareUnicodeCharacter{201C}{``}
\DeclareUnicodeCharacter{201D}{''}
\fi

\def\eg{\emph{e.g.}}
\def\ie{\emph{i.e.}}

\hypersetup{
  pdftitle={CARI: Chain-Aware Recursive Induction Towards Coherent Multi-Step Visual Reasoning},
  pdfauthor={Chengtai Li, Huiwen Chen, Jianfeng Ren, Ruibin Bai, Yitian Zhao, Xudong Jiang}
}
\title{CARI: Chain-Aware Recursive Induction Towards Coherent Multi-Step Visual Reasoning}

\renewcommand{\authorlist}{%
  \authorfont\sffamily\bfseries
  Chengtai~Li$^{1,2,*}$,
  Huiwen~Chen$^{3,*}$,
  Jianfeng~Ren$^{3,4,\dag}$,
  Ruibin~Bai$^{3,4}$,
  Yitian~Zhao$^{5}$,
  Xudong~Jiang$^{6}$%
}

\renewcommand{\affiliationlist}{%
  \affiliationfont\sffamily
  $^{1}$University of Science and Technology of China\quad
  $^{2}$Eastern Institute of Technology, Ningbo\\[2pt]
  $^{3}$The Digital Port Technologies Lab, School of Computer Science, University of Nottingham Ningbo China\\[2pt]
  $^{4}$Beacons of Excellence Research and Innovation Institute, University of Nottingham Ningbo China\\[2pt]
  $^{5}$Cixi Institute of Biomedical Engineering, Ningbo Institute of Industrial Technology, Chinese Academy of Sciences\\[2pt]
  $^{6}$School of Electrical \& Electronic Engineering, Nanyang Technological University%
}

\contribution[*]{Equal contribution}
\contribution[\dag]{Corresponding author}

\abstract{%
Prevailing Abstract Visual Reasoning (AVR) benchmarks rely on single-step dependencies, often reducing to superficial pattern matching. To address this, we introduce Chain-of-Abstract Visual Reasoning (CAVR), a new benchmark structuring AVR problems into interdependent chains requiring rule propagation across steps, including masked suffixes without ground-truth.
Correspondingly, we propose Chain-Aware Recursive Induction (CARI), an end-to-end framework that reuses the same reasoning model across all steps via shared-parameter recurrent reasoning, operating within a learned rule space. The recursion is instantiated by a Gated Attentional Recurrent Induction (GARI) block, which activates the step-appropriate rule operator via contrastive matching that suppresses appearance shortcuts, and verifies predictions via a step-adaptive gate that filters residuals to prevent error propagation.
Experiments demonstrate that CAVR substantially challenges existing AVR models, while CARI excels on CAVR and matches or surpasses state-of-the-art performance on standard AVR benchmarks, establishing coherence-guided recursive rule induction as a new paradigm for multi-step abstract reasoning.%
}

\checkdata[\faDesktop~Project Page]{\url{https://hawn999.github.io/CAVR/}}
\checkdata[\faEnvelope~Correspondence]{\email{jianfeng.ren@nottingham.edu.cn}}
\abstractlogos{%
  \raisebox{-0.5\height}{\includegraphics[height=8.4mm]{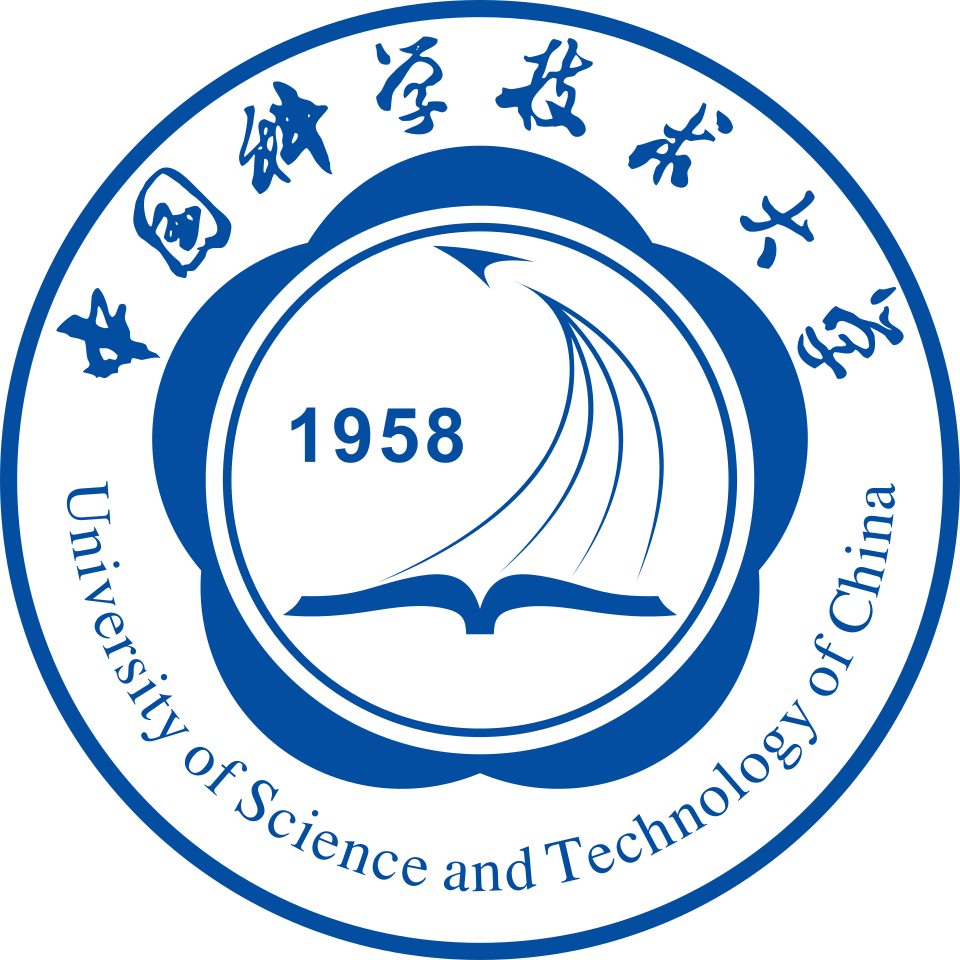}}\hspace{2.6mm}%
  \raisebox{-0.5\height}{\includegraphics[height=5.6mm]{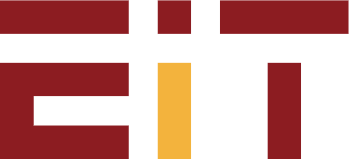}}\hspace{2.6mm}%
  \raisebox{-0.5\height}{\includegraphics[height=7.8mm]{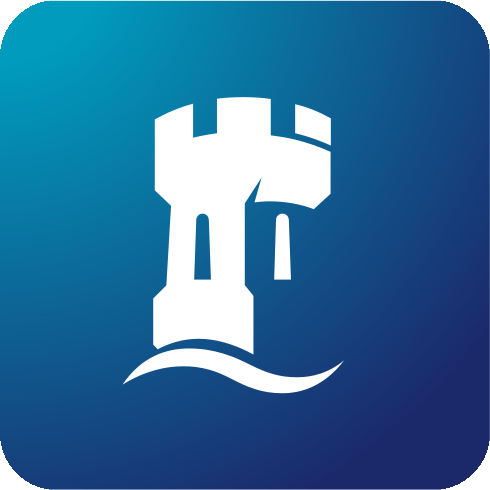}}\hspace{2.6mm}%
  \raisebox{-0.5\height}{\includegraphics[height=8.4mm]{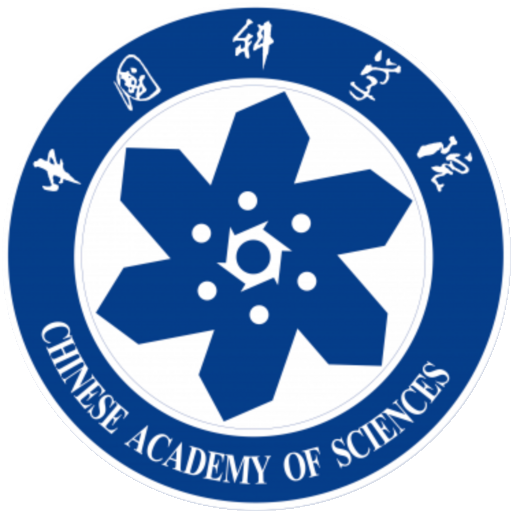}}\hspace{2.6mm}%
  \raisebox{-0.5\height}{\includegraphics[height=8.4mm]{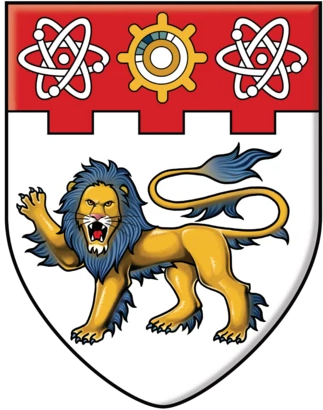}}%
}

\begin{document}

\maketitle

\section{Introduction}
\label{sec:intro}

Abstract Visual Reasoning (AVR) provides a fundamental framework for advancing machine intelligence, enabling systems to infer latent rules from visual patterns~\citep{malkinski2025deep}. Initially developed for cognitive science, AVR is now a key benchmark for evaluating reasoning and abstraction in large vision-language models~\citep{huang2023language}. Its significance lies in providing a standardized yet demanding testbed to quantify progress toward robust, human-like reasoning~\citep{makinski2025advancing}. Applications span diverse fields like automated educational assessment~\citep{li2025aera}, cognitive diagnostics~\citep{yu2024rdgt}, advanced intelligent assistants~\citep{thawakar2025llamav}, and more interpretable, reliable systems for healthcare~\citep{pan2025medvlm} and autonomous systems~\citep{pan2024vlpb}.

\begin{figure}[t]
  \centering
  \includegraphics{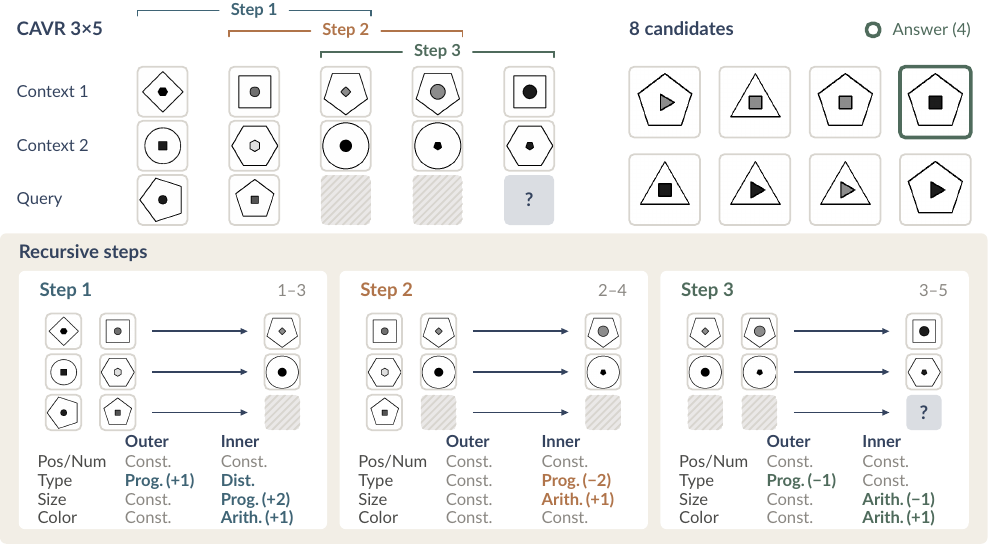}
  \caption{Three overlapping windows turn a $3\times5$ CAVR problem into a chain of predictions. The sea blue, cognac and pine green ranges mark successive steps. In each window, both context rows share a rule set. The solver applies it to the query, carrying predictions at hatched positions forward to select candidate~4 (green outline). In the ivory inset, arrows connect each pair to the panel it predicts. Outer and Inner refer to the two shapes. Pos/Num denotes position and number. Gray marks constant attributes (Const.). Bold entries give progression (Prog.), distribute-three (Dist.) and arithmetic (Arith.) rules, with signed parameters where applicable.}
  \label{fig:illustration}
\end{figure}

The field spans diverse tasks: Raven's Progressive Matrices (RPMs)~\citep{zhang2019raven}, same-different discrimination~\citep{li2024regression}, Machine Number Reasoning (MNR)~\citep{li2024darr}, and visual Bongard problems~\citep{wu2024bongard}. Among these, RPMs~\citep{zhang2019raven} remain the dominant benchmark for abstract reasoning, requiring simultaneous induction and integration of multiple rules within a single matrix. Their structured complexity offers a rigorous testbed for systematic generalization and relational reasoning, serving as a key metric for comparing AVR models~\citep{malkinski2025deep}.
However, existing RPM-style datasets typically construct each problem around a single underlying rule~\citep{benny2021scale,li2024darr}. This yields low intra-instance rule diversity across context panels, making the context-answer relationship highly regular. Consequently, models can achieve high accuracy by learning a superficial statistical mapping from context to answer features, bypassing genuine rule induction and transfer, the core objective of abstract visual reasoning.

To overcome this limitation and compel models to engage in genuine rule abstraction, reasoning must extend beyond a single step. We therefore introduce \textbf{Chain-of-Abstract Visual Reasoning (CAVR)}, which generalizes the standard \(3\times 3\) matrix to a \(3 \times K\) grid (\(K > 3\)), as illustrated in~\cref{fig:illustration}. In CAVR, the first two rows contain complete chains where the governing rule may change across steps according to a shared schedule, while the third row provides only a short visible prefix as the query. The solver must induce the rule from the full chains and recursively apply it to extrapolate the entire missing suffix. This design directly targets systematic generalization, requiring an induced rule to be faithfully applied across multiple steps, offering a more rigorous and faithful benchmark for human-like abstract reasoning.

The CAVR task introduces two core challenges beyond conventional AVR:
\begin{enumerate}[leftmargin=*,itemsep=2pt]
    \item \textit{Coherent cross-step reasoning}: Each predicted panel becomes the input for the next, compounding errors. The model must maintain self-correcting reasoning across steps where each step may follow a distinct rule, avoiding logic drift or contamination from prior steps.
    \item \textit{Transfer across heterogeneous transformations}: Since the concrete visual operation changes at each step, the solver cannot rely on surface regularity. It must instead deduce abstract relational rules from diverse transitions, disentangling logical patterns from step-specific visual content.
\end{enumerate}
These competing goals require a framework that maintains chain coherence while selectively activating rule operators as they change.

To enable effective cross-step reasoning, we propose \textbf{C}hain-\textbf{A}ware \textbf{R}ecursive \textbf{I}nduction (\textbf{CARI}). The key insight is to treat chain reasoning as a recurrent rule induction governed by a shared-parameter recursive module, rather than learning an end-to-end mapping. By reusing the same transition function across all steps, CARI forces the model to learn transferable rule dynamics that generalize across steps. This stands in contrast to prior AVR models that either operate on static matrices~\citep{benny2021scale} or learn end-to-end mappings~\citep{li2024darr,li2025dsrf}. This design decouples model capacity from chain length, supporting length-flexible generalization without step-specific weights, thereby addressing the brittleness of feed-forward solvers~\citep{yang2025neural} under long-reasoning rollouts.

To achieve coherent reasoning across steps and adaptation to heterogeneous transformations, we instantiate CARI's recursive transition with a \textbf{G}ated \textbf{A}ttentional \textbf{R}ecurrent \textbf{I}nduction (\textbf{GARI}) block through three synergistic designs.
First, differential contrastive attention (DCA) performs contrastive matching that cancels common-mode appearance similarities, surfacing transformation-consistent correspondences. This prevents visual shortcuts from biasing the activation while learning reusable rule operators across transformations.
Second, a step-adaptive error gate (SEG) filters unreliable residuals, preventing erroneous updates and stabilizing long-range rollout with only trustworthy signals.
Third, the shared transition forces the same dynamics to govern all steps, encouraging the model to encode transferable rule operators rather than step-specific mappings.
Together, these mechanisms couple coherence and generalization into one shared transition, enabling stable long-horizon extrapolation.

Our contributions are fourfold:
\begin{enumerate}[leftmargin=*,itemsep=2pt]
    \item We introduce CAVR, a task requiring long-horizon rule induction and multi-step extrapolation under varying transformations.
    \item The proposed CARI casts chain reasoning as shared-parameter recurrent rule induction with sliding-window recursion for length-flexible generalization.
    \item The proposed GARI instantiates CARI's recursion via differential contrastive attention, step-adaptive error gating, and shared-parameter dynamics, enabling coherent cross-step reasoning and robust generalization.
    \item We construct six CAVR datasets and show that CARI consistently outperforms strong AVR models across CAVR, extended long-chain, OOD, and standard benchmarks.
\end{enumerate}

\section{Related Work}
\label{sec:related}

\subsection{Abstract Visual Reasoning Tasks}
Abstract Visual Reasoning is a critical testbed for evaluating compositional and systematic reasoning toward human-level intelligence~\citep{malkinski2023a}. It assesses the reasoning fidelity and generalization of large language and multimodal systems, particularly in out-of-distribution and compositional scenarios beyond pattern recognition~\citep{chen2023large}. The field is built on RPM-style datasets such as PGM~\citep{barrett2018measuring} and RAVEN~\citep{zhang2019raven}, which evaluate the ability to infer abstract rules from visual patterns. However, models often exploit superficial statistical regularities (\eg, answer position biases, attribute co-occurrence), bypassing genuine rule induction~\citep{hu2021stratified}. This has motivated refined benchmarks: I-RAVEN~\citep{hu2021stratified} balances attribute distributions, RAVEN-FAIR~\citep{benny2021scale} decorrelates answers from rules, and SRAVEN~\citep{schug2025attention} uses discrete symbols to reduce low-level texture cues.

Recent work has extended AVR to more diverse domains. Machine Number Reasoning~\citep{li2024darr} combines arithmetic with shape arrangements, requiring numerical and spatial reasoning. RAVEN-like Video Prediction~\citep{he2025two} extends the paradigm to video sequences, where rules are induced from temporal transformations. Visual Abductive Reasoning~\citep{liang2022visual} frames AVR as causal-structure learning, evaluating whether models identify generative mechanisms behind visual sequences. Another line targets few-shot abstract concept induction, \eg, Bongard-LOGO~\citep{nie2020bongard}, Unicode Analogies Challenge~\citep{spratley2023unicode}, and Abstraction and Reasoning Corpus~\citep{chollet2019on}, which require inducing a general rule from a handful of examples.

Despite this progress, a key limitation persists: most AVR tasks involve single-step or short-context rule application, failing to capture the multi-step, compositional reasoning characteristic of human thought. Propagating rules across long, varying sequences remains an underexplored challenge.

\begin{figure}[t]
  \centering
  \includegraphics{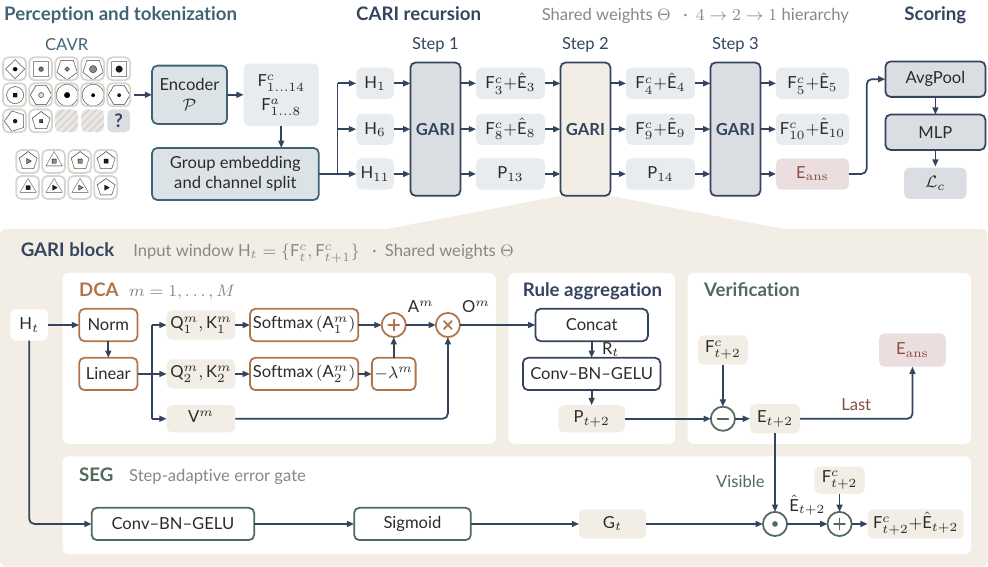}
  \caption{CARI shares GARI weights $\Theta$ across steps within a $4\rightarrow2\rightarrow1$ module hierarchy. The sea-blue encoder processes the grid and candidates in \cref{fig:illustration}; only predictions advance the query at masked positions. The ivory inset expands the Step~2 GARI block into four white sub-panels, with outlines marking operations and unbordered chips marking tensors.
  DCA (cognac) combines two softmax maps ($\oplus$) with weights $1$ and $-\max(0,\lambda^m)$, shown as $-\lambda^m$ after clamping, then multiplies by $\mathsf{V}^m$ ($\otimes$). Rule aggregation (navy) concatenates stream outputs into $\mathsf{R}_t$ and predicts $\mathsf{P}_{t+2}$. Verification and SEG (pine green) subtract the prediction from the observation ($\ominus$), gate visible residuals elementwise with $\mathsf{G}_t$ ($\odot$) and add the correction ($\oplus$). At the last query step, each candidate mismatch $\mathsf{E}_{\mathrm{ans}}$ (burgundy) bypasses SEG for scoring.}
  \label{fig:figure3}
\end{figure}

\subsection{AVR Solution Models}
AVR architectures typically adopt a dual-module design: a visual perception module and an inductive reasoning module. Visual encoders have evolved from standard CNNs in WReN~\citep{barrett2018measuring} and CoPINet~\citep{zhang2019learning} to multi-scale designs in MRNet~\citep{benny2021scale} and Vision Transformers in HCV-ARR~\citep{he2023hierarchical} and DRNet~\citep{zhao2024learning}. Other models introduce specialized inductive biases: PoNG~\citep{makinski2025advancing} and the Relational Bottleneck~\citep{zheng2025abstract} incorporate mechanisms for explicit feature modulation and relational constraint filtering.

Reasoning modules fall into two paradigms.
1)~\textit{Implicit models} (\eg, WReN~\citep{barrett2018measuring}, CoPINet~\citep{zhang2019learning}, STSN~\citep{mondal2023learning}, SCAR~\citep{malkinski2024one}, SCL~\citep{wu2020the}) project inputs into a shared latent space and score candidate panels based on compatibility. While efficient, they function as candidate matchers without engaging in explicit rule induction.
2)~\textit{Explicit models} induce rules explicitly along four lines: predict-and-verify models (\eg, PredRNet~\citep{yang2025neural}, DIRCR~\citep{zhang2026dircr}) cast reasoning around predictive errors and rule contrast; regression reasoning (\eg, R3PCL~\citep{li2024regression}, DARR~\citep{li2024darr}, DBCR~\citep{li2025dbcr}, PR-A\(^2\)CL~\citep{li2026predictive}) formulates rule inference as prediction residual regression; hierarchical architectures (\eg, SRAN~\citep{hu2021stratified}, MRNet~\citep{benny2021scale}, DCNet~\citep{zhuo2021effective}, HP\(^2\)AI~\citep{he2024hierarchical}) organize reasoning across stratified or perception-analogy levels; and neuro-symbolic methods (\eg, AlgebraicMR~\citep{xu2023abstract}, RAISE~\citep{shi2024towards}) couple algebraic/symbolic execution with generative model selection.
Iterative and compositional methods such as ARII~\citep{zhang2022learning} and CLAP~\citep{shi2023compositional} likewise learn latent rules, but target masked context reconstruction or concept-level synthesis rather than multi-step masked rollout under varying rules. Their reasoning stays single-step via step-specific heuristics or local comparisons; ours refines and propagates rule embeddings step by step.

\needspace{7\baselineskip}
\section{Proposed Method}
\label{sec:method}

\subsection{Overview of Proposed CARI}
\textbf{C}hain-of-\textbf{A}bstract \textbf{V}isual \textbf{R}easoning (\textbf{CAVR}) enables systematic multi-step reasoning.
Its synthesis engine generates $3 \times K$ RPM-style panels ($K \geq 3$); in the default $3 \times 5$ instantiation (\cref{fig:illustration}), the problem contains three consecutive $3 \times 3$ reasoning steps, with rules consistent across rows within a step but free to vary across steps. The model must induce abstract rules from observed panels and apply them recursively to determine the answer.

Formally, a CAVR task is $\langle \mathcal{Q}; \mathcal{A} \rangle$, where $\mathcal{Q}$ is a $3 \times K$ matrix with two fully observable context rows and a partially masked query row, and $\mathcal{A} = \{\bm{A}_i\}_{i=1}^8$ denotes the eight candidate answers. The objective is to induce the governing rules from the observable context and recursively extrapolate the missing query sequence. Our experiments show that the default $K=5$ poses substantial difficulty for existing AVR models, with longer chains further intensifying the challenge.

To address coherent cross-step reasoning and abstract rule transfer, we propose \textbf{C}hain-\textbf{A}ware \textbf{R}ecursive \textbf{I}nduction (\textbf{CARI}), as shown in \cref{fig:figure3}.
CARI frames chain reasoning as a recurrence over a shared rule space $\Theta$. At each step $t$, the model uses two consecutive panel features $\mathsf{F}^c_t, \mathsf{F}^c_{t+1} \in \mathbb{R}^{B \times C \times L}$ to predict the next panel:
\begin{equation}
\label{eq:transition}
\mathsf{P}_{t+2} = \Phi(\mathsf{F}^c_t, \mathsf{F}^c_{t+1}; \Theta),
\end{equation}
where $B$, $C$, $L$ are batch, channel, and token length. $\Theta$ is shared across all steps, although CAVR samples the step rule independently at each step; the recurrence thus propagates query states and re-induces the rule at every step. On visible steps, $\mathsf{P}_{t+2}$ is verified against $\mathsf{F}^c_{t+2}$; on masked steps, it drives the next recursion. This decouples the rule space from step-specific parameters, enabling length-flexible generalization.
$\Phi$ is realized by a lightweight \textbf{G}ated \textbf{A}ttentional \textbf{R}ecurrent \textbf{I}nduction (\textbf{GARI}) block, detailed next.

Following the hierarchical topology of~\citet{li2025dsrf}, we organize the recursion into $4\rightarrow2\rightarrow1$ GARI modules to capture compositional rules. At the final step, terminal mismatch per candidate is pooled to logits and optimized via binary cross-entropy over 8 independent sigmoid heads:
\begin{equation}
\mathcal{L}_c=-\sum_{i=1}^{8}\left[
y_i\log\sigma(z_i)+(1-y_i)\log\!\left(1-\sigma(z_i)\right)
\right],
\end{equation}
where $\bm{z}=[z_1,\ldots,z_8]$, $\sigma(\cdot)$ is Sigmoid, and $\bm{y}\in\{0,1\}^8$.

\subsection{Gated Attentional Recurrent Induction Block}
\label{sec:GARI}

GARI implements the recursion in \cref{eq:transition} through three synergistic mechanisms: i)~differential contrastive attention that activates the step-appropriate rule operator by canceling appearance shortcuts, ii)~structural-aware rule embedding aggregation that composes multi-stream evidence into the latent rule representation, and iii)~a step-adaptive error gate that corrects the prediction on visible steps. All components share parameters $\Theta$ across steps, enforcing transferable rule encoding. Specifically, given the local window $\mathsf{H}_t = \{\mathsf{F}^c_t, \mathsf{F}^c_{t+1}\} \in \mathbb{R}^{B\times C\times 2\times L}$, GARI uncovers the underlying rule patterns, predicts $\mathsf{P}_{t+2}$, verifies it against $\mathsf{F}^c_{t+2}$, and modulates the update via the error gate.

\noindent\textbf{Differential Contrastive Attention (DCA).} \quad
In CAVR, each step may involve a different visual operation, making appearance-level similarities misleading for rule induction. Standard self-attention conflates structural correspondences with surface cues, causing the model to latch onto spurious patterns. To address this, we introduce \textit{differential contrastive attention}, which computes two parallel attention maps and subtracts one from the other. The first captures all pairwise affinities; the second is biased toward appearance-level cues. Their difference cancels common-mode appearance similarities, amplifying transformation-consistent structural correspondences, thereby promoting rule-centric feature learning.

First, CARI decomposes the local window $\mathsf{H}_t$ into $M$ parallel streams along the channel dimension, $\mathsf{H}_t \rightarrow \{\mathsf{H}^{(m)}\}_{m=1}^{M}$ with $\mathsf{H}^{(m)} \in \mathbb{R}^{B\times (C/M)\times 2\times L}$,
where each stream operates on a sub-channel group, allowing contrastive matching to specialize on different relational aspects (\eg, \texttt{color}, \texttt{shape}, \texttt{size}) without interference. This factorization prevents a single monolithic attention from conflating heterogeneous cues, enabling each stream to independently discover and track distinct rule patterns.

For the $m$-th stream, let $\tilde{\mathsf{H}}^{(m)} = \Pi(\mathsf{H}^{(m)}) \in \mathbb{R}^{B\times 2\times L\times (C/M)}$ be a permuted view where the panel and channel dimensions are swapped. We compute two sets of query and key projections:
\begin{align}
\mathsf{Q}^{(m)}_{k}[b,p,:,:] &= \tilde{\mathsf{H}}^{(m)}[b,p,:,:] \, \bm{W}^{(m)}_{Q_k}, \\
\mathsf{K}^{(m)}_{k}[b,p,:,:] &= \tilde{\mathsf{H}}^{(m)}[b,p,:,:] \, \bm{W}^{(m)}_{K_k}, \quad k\in\{1,2\},
\end{align}
where $\bm{W}^{(m)}_{Q_k}, \bm{W}^{(m)}_{K_k} \in \mathbb{R}^{(C/M)\times d}$ are learned independently and the multiplication is applied on the last dimension, $b$ indexes the batch, and $p\in\{1,2\}$ indexes the two panels. The token-wise affinity within each panel is then:
\begin{equation}
\mathsf{A}^{(m)}_{k}[b,p,:,:]=\frac{1}{\sqrt{d}}\,
   \mathsf{Q}^{(m)}_{k}[b,p,:,:]\,\bigl(\mathsf{K}^{(m)}_{k}[b,p,:,:]\bigr)^{\top},
\label{eq:pvc_logits}
\end{equation}
yielding $\mathsf{A}^{(m)}_{k}\in\mathbb{R}^{B\times 2\times L\times L}$, where $(\cdot)^{\top}$ transposes the last two dimensions. The final attention map is obtained via a subtractive contrast that explicitly removes the appearance-focused component:
\begin{equation}
\mathsf{A}^{(m)}
= \mathrm{Softmax}\!\bigl(\mathsf{A}^{(m)}_1\bigr)
 - \mathrm{Clamp}\!\bigl(\lambda^{(m)},0,\infty\bigr)\,\mathrm{Softmax}\!\bigl(\mathsf{A}^{(m)}_2\bigr).
\label{eq:pvc_contrast}
\end{equation}
The non-negative scalable factor $\mathrm{Clamp}\!\bigl(\lambda^{(m)},0,\infty\bigr)$ stabilizes the subtraction and lets each stream control its own suppression strength. The resulting ``cleaned'' attention $\mathsf{A}^{(m)}$ is then applied to the value projection:
\begin{equation}
\mathsf{O}^{(m)}[b,p,:,:]=\mathsf{A}^{(m)}[b,p,:,:]\ \big(\tilde{\mathsf{H}}^{(m)}[b,p,:,:]\bm{W}^{(m)}_{V}\big).
\end{equation}
Unlike standard self-attention, DCA partially disentangles appearance cues via subtractive contrast, suppressing visual shortcuts while amplifying transformation-consistent correspondences, thereby favoring rule-relevant patterns over dominant appearance signals.

\noindent\textbf{Rule Embedding Aggregation.} \quad
DCA produces $M$ streams $\{\mathsf{O}^{(m)}\}$, each capturing a distinct relational aspect of the transformation. While individually informative, these streams remain fragmented and must be consolidated into a unified representation before making a prediction or verifying against evidence.
Specifically, the streams are concatenated into a latent rule embedding:
\begin{equation}
\mathsf{R}_t \triangleq \mathrm{Concat}_{m=1}^{M}\bigl(\mathsf{O}^{(m)}\bigr),
\label{eq:rule_embedding}
\end{equation}
whose factorized structure, built from disentangled streams, facilitates compositionality across relational dimensions. A lightweight prediction head then maps $\mathsf{R}_t$ to the next-panel hypothesis via a $1\times1$ convolution that mixes cross-channel features while preserving spatial layout:
\begin{equation}
\mathsf{P}_{t+2} = \mathrm{GELU}\Bigl(\mathrm{BatchNorm}\bigl(\mathrm{Conv}(\mathsf{R}_t)\bigr)\Bigr),
\label{eq:pvc_pred_head}
\end{equation}
where BatchNorm stabilizes training and GELU introduces nonlinearity.
Thus, fragmented multi-stream evidence is distilled into a compact rule embedding $\mathsf{R}_t$, enabling coherent recursive reasoning from local observations.

\noindent\textbf{Step-adaptive Error Gating (SEG).} \quad
In chain reasoning, errors accumulate silently across steps: a small misalignment in early panels can cascade into large deviations later. A natural remedy is to verify each prediction against observable evidence and use the residual to correct the representation. GARI thus computes the raw residual $\mathsf{E}_{t+2} = \mathsf{F}^c_{t+2} - \mathsf{P}_{t+2}$ on each visible step.
However, $\mathsf{E}_{t+2}$ alone is insufficient to distinguish whether a small residual reflects an accurate prediction on the active rule dimension or mere coincidence on an irrelevant one. Absorbing it indiscriminately would mix these signals, diluting the rule embedding.

SEG addresses this by estimating, from the local context, which relational dimensions carry trustworthy evidence. A deviation on a dimension with a clear pattern in preceding panels (\eg, consistent color progression) is likely rule-relevant, while a deviation on a dimension with no consistent trend is likely incidental. To capture this contextual reliability from $\mathsf{H}_t$, SEG uses a lightweight network to produce a per-element confidence mask that selectively admits rule-consistent residual components:
\begin{equation}
\mathsf{G}_t = \sigma\!\Bigl(\mathrm{GELU}\!\bigl(\mathrm{BatchNorm}\bigl(\mathrm{Conv}(\mathsf{H}_t)\bigr)\bigr)\Bigr),
\label{eq:pvc_gate}
\end{equation}
where $\mathrm{Conv}(\cdot)$ projects $\mathsf{H}_t$ to a mask matching the residual shape, followed by BatchNorm and GELU for stable training, and $\sigma(\cdot)$ squashes the output to $(0,1)$ as a per-element confidence score.
The gated correction is then:
\begin{equation}
\hat{\mathsf{E}}_{t+2} = \mathsf{G}_t \odot \mathsf{E}_{t+2}.
\label{eq:pvc_gated_err}
\end{equation}
This per-element gating ensures only residuals on dimensions with reliable contextual evidence are absorbed, maintaining coherence across the reasoning chain.

\noindent\textbf{Recursive Propagation.} \quad
CARI slides the local window forward by dropping the oldest panel and appending the next one, corrected by the gated residual from SEG:
\begin{equation}
\mathsf{H}_{t+1}=\mathrm{Concat}\!\left(\mathsf{F}^c_{t+1},\ \mathsf{F}^c_{t+2}+\hat{\mathsf{E}}_{t+2}\right),
\label{eq:pvc_update}
\end{equation}
where $\hat{\mathsf{E}}_{t+2}$ is from SEG on visible steps; on masked steps, $\mathsf{F}^c_{t+2}$ is replaced by $\mathsf{P}_{t+2}$ and the correction is omitted. This anchors the context to observable evidence while preventing noisy residuals from accumulating over long rollouts. The updated $\mathsf{H}_{t+1}$ feeds the next DCA pass.
Crucially, the same suffix masking is enforced at both training and evaluation: masked steps rely solely on recursive predictions and never access intermediate targets.

At the final step, the mismatch between the predicted and observed answer panel is used for supervision:
\begin{equation}
\mathsf{E}_{\mathrm{ans}} = \mathsf{F}_{\mathrm{ans}} - \mathsf{P}_{\mathrm{ans}},
\end{equation}
where $\mathsf{P}_{\mathrm{ans}},\mathsf{F}_{\mathrm{ans}},\mathsf{E}_{\mathrm{ans}}$ are the predicted features, target features, and residual for the answer candidate. The ground-truth label back-propagates through $\mathsf{E}_{\mathrm{ans}}$ to minimize the mismatch for the correct candidate~\citep{yang2025neural}.

\section{Construction of CAVR Datasets}
\label{sec:cavr}

We construct six CAVR datasets: \textbf{CAVR-R}, \textbf{CAVR-RF}, and \textbf{CAVR-IR}, extended from RAVEN~\citep{zhang2019raven}, RAVEN-FAIR~\citep{benny2021scale} and I-RAVEN~\citep{hu2021stratified}, each with $K=5$ and $K=6$, to benchmark multi-step abstract reasoning.

\subsection{Panel Image Generation}
We follow the Attributed Stochastic Image Grammar (A-SIG)~\citep{zhang2019raven} to hierarchically decompose an image into entities with structured attributes (\eg, \texttt{Type}, \texttt{Size}, \texttt{Color}, \texttt{Number}). We keep the original attribute types and ranges, but redesign the generator to produce long reasoning chains.
For each row $i$, the first two columns are sampled from A-SIG as base states. For subsequent columns, we sample step-wise abstract rules $\mathcal{R}_t = \{\rho_t^{(1)}, \dots, \rho_t^{(N)}\}$ (\eg, \texttt{Constant}, \texttt{Progression}, \texttt{Arithmetic}, \texttt{Distribute\_Three}) to govern transitions. The attribute state $U_{i,t}^{(n)}$ and rendered panel image $I_{i,t}$ are derived as:
\begin{equation}
\begin{aligned}
U_{i, t}^{(n)} &= \rho_t^{(n)}\!\left( U_{i, t-2}^{(n)}, U_{i, t-1}^{(n)} \right) \bmod |\mathcal{V}^{(n)}|, \\
I_{i, t} &= \Psi\!\left(\{U_{i, t}^{(n)}\}_{n=1}^{N}\right),
\end{aligned}
\end{equation}
where $\Psi$ is the rendering function, $\rho_t^{(n)}$ applies the relational logic to specific attributes at step $t$, and $|\mathcal{V}^{(n)}|$ is the attribute range size. The modulo operation ensures that the generated values remain within valid ranges throughout the chain. The same generation rule chain is applied across three rows.

\begin{table}[t]
\centering
\small
\setlength{\tabcolsep}{3.2pt}
\adjustbox{max width=\linewidth}{%
\begin{tabular}{l c c c c c c c c c c c r r}
\toprule
\multirow{2}{*}{\textbf{Methods}} & \multirow{2}{*}{\textbf{Avg.}} &
\multicolumn{2}{c}{\textbf{CAVR-R}} &
\multicolumn{2}{c}{\textbf{CAVR-RF}} &
\multicolumn{2}{c}{\textbf{CAVR-IR}} &
\multicolumn{4}{c}{\textbf{Standard Benchmarks}} &
\textbf{FLOPs} & \textbf{Params} \\
\cmidrule(lr){3-4} \cmidrule(lr){5-6} \cmidrule(lr){7-8} \cmidrule(lr){9-12}
& & $3\times5$ & $3\times6$ & $3\times5$ & $3\times6$ & $3\times5$ & $3\times6$ & \textbf{O-R} & \textbf{O-RF} & \textbf{O-IR} & \textbf{SR} & \textbf{(G)} & \textbf{(M)} \\
\midrule
\textbf{WReN}~\citep{barrett2018measuring} & 20.5 & 15.3 & 14.6 & 28.3 & 26.6 & 18.2 & 16.0 & 16.8 & 30.3 & 23.8 & 14.6 & 1.21 & 1.76 \\
\textbf{SCL}~\citep{wu2020the}             & 43.0 & 15.7 & 13.9 & 34.7 & 34.3 & 18.3 & 16.9 & 83.9 & 90.1 & 95.0 & 27.4 & 0.08 & 0.05 \\
\textbf{RelBase}~\citep{spratley2020a}      & 48.6 & 18.8 & 16.3 & 48.3 & 40.5 & 22.5 & 20.2 & 96.6 & 93.1 & 91.1 & 38.5 & 1.99 & 10.83 \\
\textbf{SRAN}~\citep{hu2021stratified}         & 36.4 & 17.3 & 15.1 & 47.0 & 40.0 & 24.8 & 19.4 & 54.3 & 72.9 & 60.8 & 12.4 & 11.27 & 45.75 \\
\textbf{MRNet}~\citep{benny2021scale}     & 43.9 & 13.7 & 14.1 & 38.5 & 25.0 & 23.2 & 20.2 & 89.7 & 88.4 & 83.5 & 42.5 & 3.58 & 4.96 \\
\textbf{STSN}~\citep{mondal2023learning}            & 43.1 & 14.0 & 12.7 & 34.1 & 12.5 & 18.8 & 12.8 & 96.9 & 95.4 & 95.7 & 38.2 & 109.85 & 0.57 \\
\textbf{DRNet}~\citep{zhao2024learning}          & 50.8 & 18.4 & 16.7 & 46.3 & 36.7 & 24.2 & 20.1 & 96.9 & 97.6 & 97.1 & 54.0 & 1.48 & 0.53 \\
\textbf{SCAR}~\citep{malkinski2024one}            & 46.7 & 18.3 & 17.8 & 42.7 & 39.7 & 22.5 & 20.9 & 85.2 & 88.4 & 86.5 & 45.2 & 0.31 & 0.72 \\
\textbf{HP$^{2}$AI}~\citep{he2024hierarchical}    & 54.8 & 19.0 & 16.0 & \underline{59.7} & \underline{50.9} & 26.4 & 22.7 & 98.8 & 98.6 & \textbf{99.4} & 56.9 & 12.82 & 6.38 \\
\textbf{PredRNet}~\citep{yang2025neural}   & 49.7 & 18.6 & 17.4 & 45.6 & 39.3 & 26.6 & 21.2 & 96.7 & 97.9 & 97.2 & 36.2 & 2.05 & 1.28 \\
\textbf{DARR}~\citep{li2024darr}             & 50.3 & 19.4 & \underline{20.4} & 44.4 & 36.4 & 21.0 & 19.9 & 99.0 & \textbf{99.2} & \textbf{99.4} & 44.1 & 8.82 & 22.80 \\
\textbf{DSRF}~\citep{li2025dsrf}
&\underline{56.3} &\underline{22.1} &19.7 &59.6 &49.5 &\underline{29.1} &\underline{24.2} &\underline{99.1} &99.1 &\textbf{99.4} &\underline{61.5} &22.10 &42.29 \\
\midrule
\rowcolor{spabg!8}
\textbf{Proposed CARI} & \textbf{62.0} & \textbf{39.1} & \textbf{25.8} & \textbf{64.5} & \textbf{51.7} & \textbf{41.2} & \textbf{27.2} & \textbf{99.2} & \textbf{99.2} & \textbf{99.4} & \textbf{72.8} & 4.77 & 1.85 \\
\bottomrule
\end{tabular}%
}
\caption{Comparisons on different AVR datasets. Avg.\ over 10 datasets. \textbf{Bold}: best, \underline{underline}: second best. CARI achieves the highest average accuracy (62.0\%), outperforming DSRF by 5.7\%, with a large margin of 17.0\% on the CAVR-R $3\times5$ task.}
\label{tab:table1}
\end{table}

\subsection{Standardized Candidate Generation}
To ensure rigor and compatibility with established literature, we construct the answer set, containing one target and seven distractors, following prior bias-mitigation protocols~\citep{zhang2019raven,benny2021scale,hu2021stratified}. We implement three candidate-generation regimes:
1)~\textbf{CAVR-R}, adapted from RAVEN~\citep{zhang2019raven}, generates distractors by locally perturbing target attributes.
2)~\textbf{CAVR-IR}, adapted from I-RAVEN~\citep{hu2021stratified}, uses independent rejection sampling to eliminate spurious context-answer correlations.
3)~\textbf{CAVR-RF}, adapted from RAVEN-FAIR~\citep{benny2021scale}, employs a symbolic solver to filter pseudo-targets that accidentally satisfy the underlying rules.
This unified design ensures that performance reflects genuine long-chain reasoning rather than answer-selection shortcuts.

\subsection{Evaluation Protocols}
For a $3 \times K$ instance, the solver observes the full context rows but only the first two panels of the query row. All subsequent intermediate panels are masked, requiring the model to infer the final panel through $K-2$ consecutive latent extrapolations. We primarily test with $K = 5$ and $K = 6$, which directly stress-test error accumulation and cross-step coherence in long-chain reasoning.
Following standard practice~\citep{zhang2019raven,hu2021stratified,benny2021scale}, we generate CAVR datasets for seven spatial configurations. Each of the six datasets contains 70,000 samples for $3 \times 5$ and $3 \times 6$ setups, randomly split 6:2:2 into training, validation, and test sets. The generator applies four logical rules to four visual attributes, with attributes and ranges inherited from prior RAVEN datasets. Dataset fidelity is verified by checking the near-identical distribution of rule-attribute pairs across splits and chain lengths, ensuring no unintended bias. Further details are provided in the Supplementary Materials.

\section{Experimental Results}
\label{sec:experiments}

\subsection{Experimental Setup}
\noindent\textbf{Datasets.} \quad
We primarily evaluate multi-step reasoning across two grid sizes ($3 \times 5$ and $3 \times 6$), each with three bias-mitigation protocols: CAVR-R, CAVR-RF, and CAVR-IR. Out-of-distribution (OOD) evaluation trains on one protocol and tests on the other two. To verify that CARI retains performance on standard tasks, we also report results on original RAVEN (O-R)~\citep{zhang2019raven}, RAVEN-FAIR (O-RF)~\citep{benny2021scale}, I-RAVEN (O-IR)~\citep{hu2021stratified}, and SRAVEN (SR)~\citep{schug2025attention}. All datasets contain 70k samples across 7 configurations (10k each), split 6:2:2 into training, validation, and test sets.

\noindent\textbf{Compared Methods.} \quad
We compare CARI with state-of-the-art AVR models spanning two paradigms.
1)~\textit{Implicit models} (\eg, WReN~\citep{barrett2018measuring}, SCL~\citep{wu2020the}, RelBase~\citep{spratley2020a}, STSN~\citep{mondal2023learning}, DRNet~\citep{zhao2024learning}, SCAR~\citep{malkinski2024one}) score candidates via latent-space compatibility, serving as baselines to assess whether explicit recursion outperforms implicit matching.
2)~\textit{Explicit models} target rule induction via generative (PredRNet~\citep{yang2025neural}), hierarchical (SRAN~\citep{hu2021stratified}, MRNet~\citep{benny2021scale}, HP$^2$AI~\citep{he2024hierarchical}), decomposed relational (DARR~\citep{li2024darr}), and multi-view relational (DSRF~\citep{li2025dsrf}) strategies.

\noindent\textbf{Implementation Details.} \quad
Following~\citet{li2025dsrf}, we report reasoning accuracy. All panel images are resized to $80 \times 80$. No auxiliary supervision is used. The backbone $\mathcal{P}$ is a 4-block ResNet~\citep{yang2025neural} outputting 128-channel feature maps. GARI uses $M = 4$ parallel DCAs. All models are trained using Adam optimizer with a learning rate of $1\times10^{-3}$, weight decay of $1\times10^{-5}$, and a batch size of 128 for 100 epochs, on two NVIDIA L20 GPUs.
All baselines share the same splits, resolution, and schedule, with panel-level supervision only and no rule or attribute labels.

\begin{table}[t]
\centering
\small
\setlength{\tabcolsep}{5pt}
\adjustbox{max width=\linewidth}{%
\begin{tabular}{l c cc cc cc}
\toprule
\multirow{2}{*}{\textbf{Methods}} & \multirow{2}{*}{\textbf{Avg.}}
& \multicolumn{2}{c}{\textbf{Trained on CAVR-R}}
& \multicolumn{2}{c}{\textbf{Trained on CAVR-RF}}
& \multicolumn{2}{c}{\textbf{Trained on CAVR-IR}} \\
\cmidrule(lr){3-4}\cmidrule(lr){5-6}\cmidrule(lr){7-8}
& &
\textbf{CAVR-RF} & \textbf{CAVR-IR} &
\textbf{CAVR-R} & \textbf{CAVR-IR} &
\textbf{CAVR-R} & \textbf{CAVR-RF} \\
\midrule
\textbf{WReN}~\citep{barrett2018measuring}               & 18.7/17.3 & 22.3/20.8 & 14.4/13.3 & 17.7/16.8 & 20.3/18.3 & 10.9/10.3 & 26.4/24.6 \\
\textbf{SCL}~\citep{wu2020the}               & 20.5/19.4 & 27.2/26.8 & 14.7/13.7 & 17.7/15.9 & 20.6/19.0 & 10.9/9.9 & 31.7/31.3 \\
\textbf{RelBase}~\citep{spratley2020a}        & 28.6/23.3 & 37.8/\underline{31.7} & 18.4/16.8 & 21.3/19.0 & 25.8/23.4 & \underline{20.2}/11.7 & 48.1/37.1 \\
\textbf{SRAN}~\citep{hu2021stratified}           & 26.7/23.4 & 36.7/31.0 & 20.3/16.8 & 19.7/21.7 & 28.3/26.1 & 12.2/12.5 & 43.2/32.1 \\
\textbf{MRNet}~\citep{benny2021scale}       & 23.1/20.6 & 30.7/27.3 & 19.4/17.7 & 15.8/15.5 & 27.0/19.9 & 9.7/11.5 & 35.8/31.8 \\
\textbf{STSN}~\citep{mondal2023learning}             & 20.3/11.9 & 27.2/10.0 & 15.3/10.8 & 16.4/14.8 & 21.2/14.8 & 10.0/9.1 & 31.5/11.7 \\
\textbf{DRNet}~\citep{zhao2024learning}           & 26.8/22.2 & 36.9/28.9 & 20.0/16.5 & 21.0/19.0 & 27.6/23.1 & 12.8/11.7 & 42.7/33.7 \\
\textbf{SCAR}~\citep{malkinski2024one}             & 25.5/23.7 & 34.3/31.3 & 18.7/17.4 & 21.1/20.4 & 26.0/23.9 & 13.0/12.5 & 39.8/36.6 \\
\textbf{HP$^{2}$AI}~\citep{he2024hierarchical}     & 32.0/24.0 & \underline{47.6}/26.2 & 22.2/16.6 & 22.1/\underline{23.9} & 31.0/\underline{29.0} & 13.5/12.5 & \underline{55.7}/35.6 \\
\textbf{PredRNet}~\citep{yang2025neural}    & 27.6/23.5 & 36.1/30.7 & 22.2/\underline{17.8} & 21.3/20.0 & 30.9/24.7 & 13.1/12.3 & 41.9/35.7 \\
\textbf{DARR}~\citep{li2024darr}             & 25.7/21.1 & 35.2/27.9 & 17.5/16.5 & 22.6/17.4 & 24.2/19.7 & 13.8/12.6 & 40.8/32.6 \\
\textbf{DSRF}~\citep{li2025dsrf}
& \underline{32.6}/\underline{25.0} & 43.3/27.2 & \underline{23.8}/16.7 & \underline{27.7}/23.2 & \underline{34.1}/28.0 & 18.6/\underline{16.1} & 47.9/\underline{38.7} \\
\midrule
\rowcolor{spabg!8}
\textbf{Proposed CARI}                       & \textbf{45.2/32.1} & \textbf{52.1/41.1} & \textbf{34.9/22.8} & \textbf{46.2/30.2} & \textbf{48.6/31.9} & \textbf{28.5/18.6} & \textbf{60.8/48.3} \\
\bottomrule
\end{tabular}%
}
\caption{Cross-protocol OOD transfer on CAVR: trained on one protocol, tested on the other two. Each cell shows $3\times5$/$3\times6$ accuracy. Avg.\ over six transfer tasks. CARI achieves the highest average (45.2\%/32.1\%), outperforming DSRF by 12.6\%/7.1\%, demonstrating robust rule transfer across protocols.}
\label{tab:ood_compact}
\end{table}

\subsection{Comparisons on CAVRs and RAVENs}
\cref{tab:table1} reveals a clear divide: modern AVR models saturate on standard RAVEN variants yet collapse on CAVR, indicating that multi-step recursion and heterogeneous rule transitions pose challenges absent in one-step reasoning. CARI attains the highest average accuracy (62.0\%), exceeding DSRF~\citep{li2025dsrf} by 5.7\%, with the largest gap on CAVR tasks where recursive rule induction directly targets cross-step reasoning and rule transfer. On standard benchmarks, CARI remains competitive (99.2\% on O-R and O-RF, 99.4\% on O-IR, 72.8\% on SR), showing that its recursive formulation does not compromise conventional performance.

Against the strongest baseline DSRF~\citep{li2025dsrf}, CARI improves consistently on all CAVR tasks while matching or exceeding standard benchmarks. The average gain (62.0\% vs.\ 56.3\%) stems from three design choices: DCA removes the appearance shortcuts induced by DSRF's additive attention; the step-adaptive gate attenuates unreliable residual corrections on visible steps, limiting error accumulation at masked steps; and terminal mismatch scoring assesses rule compliance directly rather than feature similarity. These three components jointly account for the gain.

Increasing the grid from $3\times5$ to $3\times6$ lowers accuracy for all methods but two marginal exceptions on CAVR-R, indicating that longer rollouts amplify reasoning difficulty: CARI itself drops from 39.1\% to 25.8\% (CAVR-R), 64.5\% to 51.7\% (CAVR-RF), and 41.2\% to 27.2\% (CAVR-IR). CARI nonetheless remains the top performer on all three $3\times6$ protocols, though its margin narrows unevenly, suggesting that the cost of an extra step depends on each protocol's reasoning demands. Long-horizon coherence thus remains an open challenge in AVR.

In summary, CARI's recursive rule induction, DCA, and step-adaptive error gating enable coherent long-chain reasoning that surpasses both implicit and explicit paradigms, without sacrificing standard benchmark performance.

\begin{table}[!t]
\centering
\small
\setlength{\tabcolsep}{0pt}
\begin{tabular*}{\linewidth}{@{\extracolsep{\fill}} l ccccccc @{}}
\toprule
\textbf{Train $\backslash$ Test} & \textbf{Ctr} & \textbf{$2\times2$} & \textbf{$3\times3$} & \textbf{L--R} & \textbf{U--D} & \textbf{O--IC} & \textbf{O--IG} \\
\midrule
\textbf{Ctr} & 60.8/\textbf{62.0} & \textbf{53.2}/41.2 & \textbf{55.4}/44.7 & \textbf{46.3}/23.8 & \textbf{48.1}/25.4 & \textbf{52.2}/34.6 & 52.0/\textbf{55.0} \\
\textbf{$2\times2$} & \textbf{54.2}/36.5 & \textbf{77.5}/70.8 & \textbf{64.3}/50.2 & \textbf{52.1}/27.4 & \textbf{54.4}/29.1 & \textbf{59.2}/39.2 & 54.0/\textbf{58.0} \\
\textbf{$3\times3$} & \textbf{55.1}/41.8 & \textbf{64.2}/52.0 & \textbf{78.7}/71.0 & \textbf{55.2}/31.0 & \textbf{57.1}/33.1 & \textbf{63.2}/45.5 & \textbf{65.1}/55.0 \\
\textbf{L--R} & \textbf{45.3}/28.4 & \textbf{51.1}/34.6 & \textbf{54.2}/39.8 & \textbf{59.1}/50.0 & \textbf{46.2}/23.8 & \textbf{50.3}/31.9 & \textbf{52.2}/40.1 \\
\textbf{U--D} & \textbf{47.2}/30.1 & \textbf{53.3}/36.8 & \textbf{56.2}/42.4 & \textbf{46.4}/24.5 & \textbf{62.7}/52.3 & \textbf{52.3}/32.4 & \textbf{54.2}/41.0 \\
\textbf{O--IC} & 46.0/\textbf{48.0} & \textbf{58.2}/44.0 & \textbf{55.4}/49.2 & \textbf{50.2}/30.5 & \textbf{52.4}/32.0 & \textbf{56.7}/44.0 & \textbf{54.5}/45.2 \\
\textbf{O--IG} & 49.0/\textbf{52.0} & \textbf{60.1}/47.5 & \textbf{64.2}/53.1 & \textbf{52.1}/34.0 & \textbf{54.1}/37.2 & \textbf{61.2}/44.3 & 64.5/\textbf{74.0} \\
\bottomrule
\end{tabular*}
\caption{Cross-configuration OOD transfer accuracy (\%) on $3\times5$ CAVR-RF; cells report CARI/DSRF, with training on rows and testing on columns. Over the 42 off-diagonal pairs, CARI averages 54.1\% vs.\ 39.2\% for DSRF, winning 38.}
\label{tab:cross_config}
\end{table}

\subsection{Comparisons on OOD Settings}
\cref{tab:ood_compact} reports cross-protocol transfer results under OOD settings, where models are trained on one protocol and tested on the other two. Each entry shows $3\times5$/$3\times6$ accuracy, with averages over all six transfer tasks. The results reveal two key observations.
1)~CARI achieves robust OOD generalization across all transfer directions. It attains the highest average cross-protocol accuracy (45.2\%/32.1\%), surpassing DSRF~\citep{li2025dsrf} (32.6\%/25.0\%) by 12.6\% on $3\times5$ and 7.1\% on $3\times6$, with consistent improvements across all six transfer tasks. Moreover, CARI ranks first on every individual transfer task, while DSRF ranks second on overall average. CARI's consistent top ranking confirms that CARI's advantage is structural rather than protocol-dependent.
In contrast, implicit models such as WReN~\citep{barrett2018measuring} and SCL~\citep{wu2020the} collapse to near-random levels (18\%--20\%) under OOD, while even DSRF~\citep{li2025dsrf} suffers a substantial OOD drop, revealing their sensitivity to protocol shifts. CARI's sustained advantage validates that its recursive rule induction learns genuinely transferable rule operators.
2)~Longer chains also reduce OOD transfer gains. Across most transfer directions, CARI's $3\times5$ advantage exceeds that on $3\times6$, echoing the in-distribution pattern. The average lead over DSRF also drops from 12.6\% to 7.1\%, indicating that OOD difficulty compounds with rollout length. This degradation affects nearly all methods, suggesting longer chains pose a fundamental challenge under distribution shift.
In summary, CARI achieves robust cross-protocol transfer, consistently outperforming all baselines across every OOD setting by learning transferable rule representations.

Beyond candidate-generation protocol shifts, \cref{tab:cross_config} evaluates cross-configuration transfer on $3\times5$ CAVR-RF by training on one spatial layout and testing on the six unseen ones. Across 42 off-diagonal pairs, CARI averages 54.1\% vs.\ 39.2\% for DSRF and wins 38, \eg, 55.2\% vs.\ 31.0\% from $3\times3$ to L--R and 54.4\% vs.\ 29.1\% from $2\times2$ to U--D. This indicates that CARI's rule operators transfer across unseen spatial layouts rather than memorizing layout-specific cues.

\begin{table}[!t]
\centering
\begin{minipage}[t]{0.42\linewidth}
\centering
\small
\setlength{\tabcolsep}{0pt}
\renewcommand{\arraystretch}{1.34}
\begin{tabular*}{\linewidth}{@{\extracolsep{\fill}} l ccc @{}}
\toprule
\multirow{2}{*}{\textbf{Dataset}} & \multicolumn{3}{c}{\textbf{Chain Length}} \\
\cmidrule(lr){2-4}
& $3\times7$ & $3\times8$ & $3\times9$ \\
\midrule
\textbf{CAVR-R} & \textbf{18.2}/16.2 & \textbf{17.3}/13.5 & \textbf{17.5}/14.2 \\
\textbf{CAVR-RF} & \textbf{43.6}/40.9 & \textbf{41.8}/28.4 & \textbf{37.8}/24.7 \\
\textbf{CAVR-IR} & \textbf{24.1}/19.9 & \textbf{20.6}/15.0 & \textbf{18.8}/14.5 \\
\bottomrule
\end{tabular*}
\caption{Long-chain accuracy on CAVR for separately trained $K{=}7,8,9$ models (CARI/DSRF). CARI leads in all nine settings.}
\label{tab:long_chain}
\end{minipage}
\hfill
\begin{minipage}[t]{0.55\linewidth}
\centering
\small
\setlength{\tabcolsep}{3pt}
\renewcommand{\arraystretch}{1.04}
\begin{tabularx}{\linewidth}{@{} l c c *{4}{>{\centering\arraybackslash}X} @{}}
\toprule
\multirow{2}{*}{\textbf{Methods}} & \textbf{CAVR-R} & \textbf{CAVR-IR} & \multicolumn{4}{c}{\textbf{CAVR-RF}} \\
\cmidrule(lr){2-2}\cmidrule(lr){3-3}\cmidrule(lr){4-7}
& $3\times6$ & $3\times6$ & $3\times6$ & $3\times7$ & $3\times8$ & $3\times9$ \\
\midrule
\textbf{RelBase} & 13.8 & 15.6 & 27.9 & 20.8 & 16.5 & 13.0 \\
\textbf{PredRNet} & 14.3 & 16.5 & 30.4 & 22.4 & 18.1 & 14.2 \\
\textbf{DSRF} & 17.7 & 20.2 & 42.7 & 31.8 & 21.4 & 16.3 \\
\midrule
\rowcolor{spabg!8}
\textbf{CARI} & \textbf{23.9} & \textbf{25.8} & \textbf{48.3} & \textbf{39.7} & \textbf{32.1} & \textbf{25.4} \\
\bottomrule
\end{tabularx}
\caption{Zero-shot cross-length generalization: $K{=}5$ checkpoints are evaluated on $K{=}6$--$9$ chains without fine-tuning.}
\label{tab:cross_length}
\end{minipage}
\end{table}

\subsection{Long-Chain and Cross-Length Generalization}
To test scalability to longer horizons, \cref{tab:long_chain} compares CARI with the strongest baseline DSRF~\citep{li2025dsrf} when both are trained separately at $K=7,8,9$. CARI outperforms DSRF in all nine settings, and its margin grows markedly with chain length, \eg, from 2.7\% at $3\times7$ to 13.4\% at $3\times8$ and 13.1\% at $3\times9$ on CAVR-RF.

To test generalization beyond the training horizon, \cref{tab:cross_length} evaluates $K{=}5$ checkpoints on $K{=}6$--$9$ without fine-tuning. CARI outperforms all baselines in every setting, with zero-shot $3\times6$ accuracy within 1.4\%--3.4\% of direct $K{=}6$ training and a persistent 5.6\%--10.7\% lead over DSRF on CAVR-RF. These results indicate that CARI's shared-parameter recursion better generalizes to unseen chain lengths.

\begin{table}[!t]
\centering
\small
\setlength{\tabcolsep}{4pt}
\begin{tabularx}{0.92\linewidth}{@{} l *{6}{>{\centering\arraybackslash}X} @{}}
\toprule
\multirow{2}{*}{\textbf{Model Variant}} & \multicolumn{2}{c}{\textbf{CAVR-R}} & \multicolumn{2}{c}{\textbf{CAVR-RF}} & \multicolumn{2}{c}{\textbf{CAVR-IR}} \\
\cmidrule(lr){2-3} \cmidrule(lr){4-5} \cmidrule(lr){6-7}
& $3\times5$ & $3\times6$ & $3\times5$ & $3\times6$ & $3\times5$ & $3\times6$ \\
\midrule
\rowcolor{spabg!8}
\textbf{Full CARI} & \textbf{39.1} & \textbf{25.8} & \textbf{64.5} & \textbf{51.7} & \textbf{41.2} & \textbf{27.2} \\
\quad w/o GARI & 21.5 & 18.5 & 48.2 & 41.2 & 27.5 & 21.5 \\
\quad w/o DCA & 24.5 & 19.2 & 50.3 & 42.5 & 29.1 & 22.4 \\
\quad w/o SEG & 33.8 & 22.5 & 58.6 & 48.1 & 35.2 & 24.6 \\
\midrule
HP$^2$AI & 19.0 & 16.0 & 59.7 & 50.9 & 26.4 & 22.7 \\
\quad $\rightarrow$GARI & 26.5 & 22.2 & 61.2 & 51.6 & 34.8 & 24.5 \\
\cmidrule(lr){2-7}
DARR & 19.4 & 20.4 & 44.4 & 36.4 & 21.0 & 19.9 \\
\quad $\rightarrow$GARI & 26.0 & 22.1 & 52.5 & 43.5 & 36.5 & 22.8 \\
\cmidrule(lr){2-7}
PredRNet & 18.6 & 17.4 & 45.6 & 39.3 & 26.6 & 21.2 \\
\quad $\rightarrow$GARI & 29.1 & 21.5 & 54.3 & 46.1 & 34.5 & 23.4 \\
\midrule
$M=1$ & 34.4 & 21.5 & 53.2 & 44.8 & 36.6 & 23.5 \\
$M=2$ & 35.2 & 22.4 & 55.1 & 46.5 & 36.3 & 23.8 \\
$M=3$ & 37.5 & 24.1 & 59.4 & 48.2 & 38.1 & 25.4 \\
\rowcolor{spabg!8}
$M=4$ & \textbf{39.1} & \textbf{25.8} & \textbf{64.5} & \textbf{51.7} & \textbf{41.2} & \textbf{27.2} \\
$M=5$ & 38.6 & 25.1 & 62.1 & 49.5 & 39.9 & 26.3 \\
\bottomrule
\end{tabularx}
\caption{Ablations on CAVR. \textit{Top}: component dropouts. \textit{Middle}: replacing reasoning blocks with GARI ($\rightarrow$GARI). \textit{Bottom}: DCA count $M$ ($M{=}4$ optimal).}
\label{tab:ablation_combined}
\end{table}

\subsection{Ablation Studies}
\cref{tab:ablation_combined} ablates CARI's three components on CAVR. Removing GARI incurs the largest drop (39.1\% to 21.5\% on CAVR-R $3\times5$), marking it as the main driver; DCA and SEG contribute further via state-update stabilization and residual-correction attenuation, respectively.

Plugging GARI into existing reasoning blocks, including HP$^2$AI~\citep{he2024hierarchical}, DARR~\citep{li2024darr}, and PredRNet~\citep{yang2025neural}, consistently boosts their performance (\eg, from 18.6\% to 29.1\% for PredRNet on CAVR-R $3\times5$), demonstrating GARI's effectiveness as a plug-and-play reasoning module. But the resulting accuracy remains below full CARI, confirming that CARI's complete architecture provides additional benefits beyond the GARI block alone.

Varying DCA streams $M$ peaks at $M=4$ across all settings. Multiple streams capture diverse contrasts, enriching discriminative information and state quality. Accuracy rises from $M=1$ to $M=4$, then slightly declines at $M=5$ due to potential overfitting. We set $M=4$ by default.

\begin{table}[!t]
\centering
\small
\setlength{\tabcolsep}{0pt}
\begin{tabular*}{0.92\linewidth}{@{\extracolsep{\fill}} l ccc cccc @{}}
\toprule
\multirow{2}{*}{\textbf{Dataset}} & \multicolumn{3}{c}{\textbf{$3\times5$ Rollout Steps}} & \multicolumn{4}{c}{\textbf{$3\times6$ Rollout Steps}} \\
\cmidrule(lr){2-4}\cmidrule(lr){5-8}
& Step 1 & Step 2 & Step 3 & Step 1 & Step 2 & Step 3 & Step 4 \\
\midrule
\textbf{CAVR-R} & 73.2 & 58.0 & 39.1 & 72.5 & 57.7 & 37.2 & 25.8 \\
\textbf{CAVR-RF} & 84.7 & 76.1 & 64.5 & 83.9 & 73.9 & 63.3 & 51.7 \\
\textbf{CAVR-IR} & 73.9 & 59.5 & 41.2 & 73.4 & 59.1 & 39.3 & 27.2 \\
\bottomrule
\end{tabular*}
\caption{Step-wise panel accuracy of CARI on $3\times5$ and $3\times6$ CAVR datasets.}
\label{tab:stagewise}
\end{table}

\subsection{Step-wise Accuracy Analysis}
To examine multi-step reasoning beyond final-answer accuracy, \cref{tab:stagewise} reports intermediate panel accuracy at each rollout step. Since CARI is trained with panel-level supervision only, these predictions are not fitted to step-level labels. Accuracy declines monotonically with depth on all three protocols and both chain lengths, \eg, from 84.7\% to 64.5\% on CAVR-RF $3\times5$ and from 73.4\% to 27.2\% on CAVR-IR $3\times6$. Early steps stay closely aligned across lengths (Step~1: 73.2\% vs.\ 72.5\% on CAVR-R, 84.7\% vs.\ 83.9\% on CAVR-RF, 73.9\% vs.\ 73.4\% on CAVR-IR), while the gap widens with depth, consistent with errors accumulating over the rollout rather than being confined to local rule induction.

\subsection{Time Analysis}
\cref{tab:table1} compares computational cost (GFLOPs) and parameter size. CARI achieves a strong efficiency--accuracy trade-off, using only 4.77 GFLOPs and 1.85M parameters, substantially lighter than DSRF~\citep{li2025dsrf} (22.10 GFLOPs, 42.29M) while outperforming it by 5.7\% on average accuracy. CARI is also more efficient than strong baselines like HP$^2$AI~\citep{he2024hierarchical} (12.82 GFLOPs, 6.38M) and DARR~\citep{li2024darr} (8.82 GFLOPs, 22.80M), confirming that its gains are not from scaling.

\section{Conclusion and Future Work}
\label{sec:conclusion}

We introduce CAVR, a $3\times K$ chain-completion benchmark requiring long-horizon rule induction and multi-step recursive extrapolation. To address its core challenges, \ie, coherent cross-step reasoning and transfer across heterogeneous transformations, we propose CARI, which casts chain reasoning as shared-parameter state recursion. Its GARI block couples differential contrastive attention, step-adaptive error gating, and shared dynamics for length-flexible generalization. Experiments across all ten benchmarks (six CAVR and four standard AVR datasets) show CARI achieves 62.0\% average accuracy with only 1.85M parameters, outperforming DSRF (56.3\%, 42.29M). Ablations and OOD evaluation confirm its transferable rule representations.

Future work includes generalizing CARI to unseen rule families and novel rule compositions, and transferring it to non-synthetic visual domains.

\bibliographystyle{plainnat}
\bibliography{references}

\end{document}